\documentclass{article}
\usepackage[T1]{fontenc}
\usepackage{iclr2027_conference,times}
\usepackage{amsmath,amssymb,amsthm,mathtools}
\usepackage{booktabs,tabularx,array}
\usepackage{multirow}
\usepackage{graphicx,microtype}
\usepackage[table]{xcolor}
\definecolor{mhbgreen}{HTML}{EFF7F3}
\definecolor{mhbmaskgray}{HTML}{E4E8ED}
\usepackage{enumitem}
\usepackage{algorithm}
\usepackage{algpseudocode}
\usepackage{tikz}
\usetikzlibrary{arrows.meta,positioning}
\usepackage{url}
\usepackage[hyperfootnotes=false]{hyperref}
\hypersetup{hidelinks,pdftitle={PaRDi: Learning to Preserve and Revise with Discrete Diffusion},
 pdfauthor={Haoxiang Cao, Jiajiong Cao, Bao Tang, JiaHao Guo, Shenhui Zhang, Xuanpu Zhang, Changqian Yu, Chaoqun Wang}}
\usepackage[nameinlink,capitalize,noabbrev]{cleveref}

\theoremstyle{remark}

\newcommand{\V}{\mathcal V}
\newcommand{\masktok}{\texttt{<MASK>}}
\newcommand{\Vm}{\mathcal V_{\masktok}}

\newcommand{\br}{\mathrm{br}}

\newcommand{\PoisKL}{D_{\mathrm{rate}}}

\newcommand{\E}{\mathbb E}

\newcommand{\shadedrowstrut}{\rule[-0.35\baselineskip]{0pt}{1.3\baselineskip}}

\title{PaRDi: Learning to Preserve and Revise with Discrete Diffusion}
\author{\parbox[t]{\dimexpr\textwidth-2\tabcolsep\relax}{\centering
\textbf{Haoxiang Cao\textsuperscript{1,2,\S}\quad
Jiajiong Cao\textsuperscript{2}\quad
Bao Tang\textsuperscript{2,3,\S}\quad
JiaHao Guo\textsuperscript{2,3,\S}}\\[3pt]
\textbf{Shenhui Zhang\textsuperscript{2,4,\S}\quad
Xuanpu Zhang\textsuperscript{2,\S}\quad
Changqian Yu\textsuperscript{2,\textdaggerdbl}\quad
Chaoqun Wang\textsuperscript{1,\textdagger}}\\[6pt]
{\normalfont\normalsize
\textsuperscript{1}South China Normal University\quad
\textsuperscript{2}KlingAI Research\\[2pt]
\textsuperscript{3}Huazhong University of Science and Technology\quad
\textsuperscript{4}Shanghai Jiao Tong University}
}}
\iclrfinalcopy
\renewcommand{\footnoterule}{\kern-3pt\hrule width\columnwidth\kern2.6pt}
\begin{document}
\maketitle
\fancyhead[L]{Preprint}
\begingroup
\renewcommand{\thefootnote}{}
\makeatletter
\long\def\@makefntext#1{\noindent #1}
\makeatother
\footnotetext{\textsuperscript{\textdaggerdbl}Project lead.\quad
\textsuperscript{\textdagger}Corresponding authors.\\
\textsuperscript{\S}Work done during internship in KlingAI Research.}
\endgroup
\begin{abstract}
Existing discrete diffusion methods for image editing often encode the source as a reference sequence and generate a separate target from a fully masked canvas---a paradigm we call \emph{reference-based regeneration}.
This forces even content meant to remain unchanged to be generated again, potentially introducing unwanted drift, such as background changes during foreground edits or facial changes during clothing edits.
We introduce PaRDi, a discrete diffusion framework that starts from the source canvas and models preservation and repeated revision within the same dynamics.
Each token can retain its value or pass through \texttt{<MASK>} before taking a new value, and newly generated tokens remain eligible for further revision.
These asynchronous updates produce partially revised canvases in which preserved source tokens and completed revisions jointly guide subsequent generation, supporting both local and image-wide edits.
Endpoint-conditioned bridges, combined with constant paths at unchanged positions, analytically provide training-state distributions and transition targets, yielding training canvases and transition-matching objectives without hand-designed remasking trajectories.
PaRDi achieves 6.98 on GEdit-EN, 3.95 on ImgEdit, and 92.27\% background retention on PIE-Bench.
Extending in-place editing to visual reasoning, PaRDi attains 87.29\% average accuracy, outperforming DiffThinker's 75.36\%.
\end{abstract}

\section{Introduction}
\label{sec:introduction}

\begin{figure}[t]
\centering
\includegraphics[width=\linewidth]{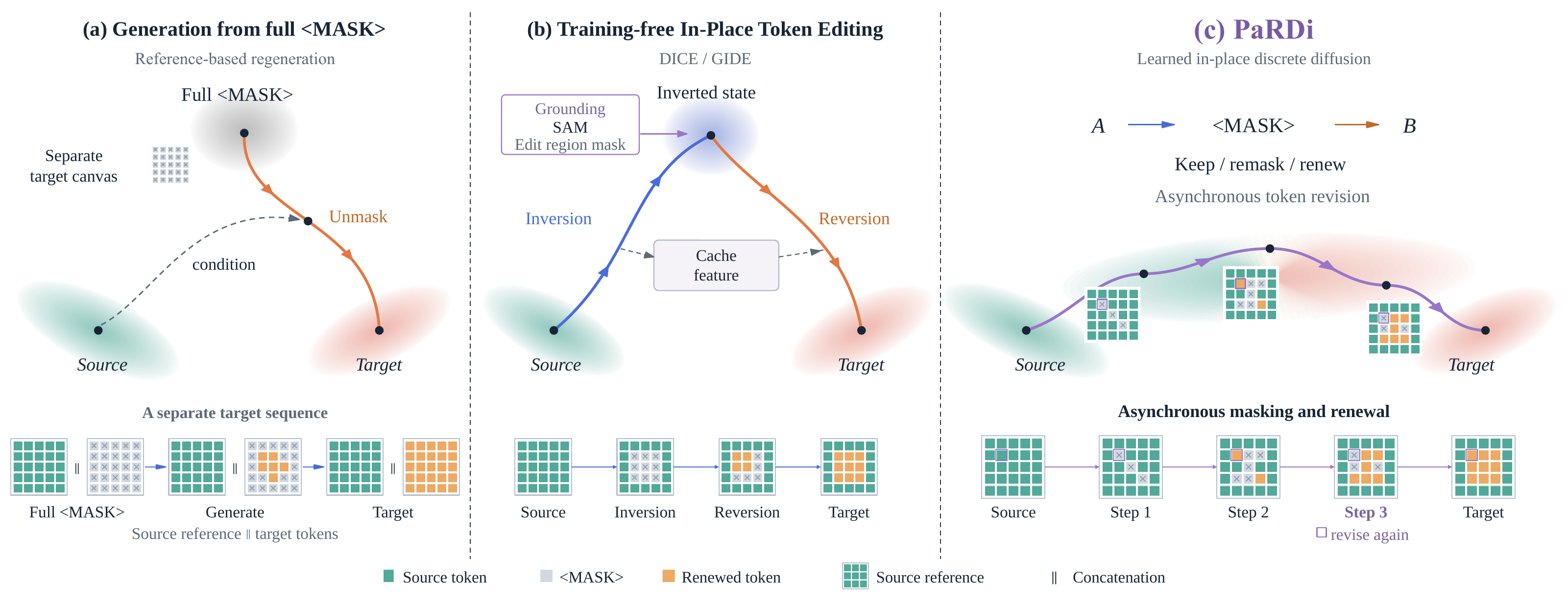}
\vspace{-2mm}
\caption{Image-editing trajectories.
(a) Reference-based regeneration generates a separate target from \texttt{<MASK>}, using the source as a reference sequence.
(b) Training-free in-place methods reuse source information: GIDE \citep{zhu2026gide} masks its grounded edit region before refilling it, whereas DICE \citep{he2024dice} follows a mask schedule and reuses inversion residuals.
(c) PaRDi revises the source canvas in place, allowing source, \texttt{<MASK>}, and renewed tokens to coexist.}
\label{fig:editing-overview}
\vspace{-5mm}
\end{figure}

Motivated by the prospect of modeling text and images jointly as token sequences, recent work has made rapid progress in discrete visual generation \citep{inclusionai2026llada20uni,peng2026uniar,cui2025emu3}.
Within this paradigm, discrete diffusion offers parallel updates with bidirectional attention, making it attractive for long, spatially structured visual sequences compared with autoregressive next-token prediction \citep{chang2022maskgit,austin2021d3pm,sahoo2024mdlm,shi2024md4}.
For image editing, widely used absorbing-state discrete diffusion \citep{bond2022unleashing,shi2026beyond} formulations generate a separate target sequence from a fully masked canvas while encoding the source as a reference sequence---a paradigm we call \emph{reference-based regeneration} (\cref{fig:editing-overview}a).

Generating a separate target requires reconstructing even content meant to remain unchanged, exposing it to potential drift.
Recent remasking methods enable iterative refinement of generated tokens \citep{wang2025remdm,zhao2026informed,li2026nemotronimage}, but in this setup they revise the separate target sequence rather than the source itself.
By contrast, editing the source canvas in place lets retained tokens keep their values and provide clean context for modifications (\cref{fig:editing-overview}c).

Editing in place \citep{chang2023muse,kulikov2025flowedit,fang2026model} still requires defining how revisions unfold and how to learn them.
The recently proposed Reflective Masking \citep{zhang2026reflective} uses hand-designed revision trajectories and token-wise cross-entropy to learn keep, remask, and reveal decisions.
It uses mask-all-then-refill inference for image editing and introduces History Reference to retain information from earlier revisions. 
% (Figure~11c).
We seek a source-to-target diffusion that provides training states and transition supervision from the same process, without a separate history mechanism.

Discrete diffusion evolves as a Markov process \citep{gu2022vqdiffusion,austin2021d3pm,hoogeboom2021argmax,lou2023sedd}; conditioning it on paired source and target endpoints yields a Markov bridge between them.
We introduce \emph{PaRDi}, a framework that uses this construction to model preservation and repeated revision on the source canvas.
Source and generated tokens can retain their values or pass through \texttt{<MASK>} to take new values (\cref{fig:editing-overview}c).
Different positions enter and leave \texttt{<MASK>} at different times, allowing edits to proceed without first clearing all positions that need to change.
Retained source tokens and newly revised tokens jointly provide context for subsequent updates.
The model updates this single canvas in parallel for local or image-wide edits, without a separate fully masked target sequence or history mechanism.

Paired source-target images specify endpoints but not the intermediate canvases or revisions connecting them.
PaRDi combines MASK-hub bridges for changed endpoints with constant paths at unchanged positions.
The resulting process analytically supplies training canvases and transition targets for discrete-time posterior matching \citep{austin2021d3pm} and continuous-time rate matching \citep{campbell2022ct}.
This supervision covers how the canvas evolves toward the target, including preserving and remasking visible tokens.
The model learns these dynamics through target-token prediction, without hand-designed remasking trajectories or action labels.
At inference, the model predicts target-token probabilities, which the bridge analytically converts into transition probabilities or rates for sampling keep, remask, and renew updates.

Editing experiments show improved quality and source preservation with lower latency than reference-based regeneration.
Ablations under the shared PaRDi sampler show that bridge-derived training states and transition matching jointly improve performance.
We further test these dynamics on visual reasoning tasks \citep{he2025diffthinker}, where the revised canvas must satisfy the problem's constraints.
Revision-budget ablations show that repeated revision improves reasoning accuracy under the same update sampling schedule.

Our contributions are threefold.
\begin{enumerate}[leftmargin=*,itemsep=2pt,topsep=3pt]
\item \textbf{Discrete Diffusion for In-Place Token Editing.}
We introduce PaRDi, a discrete diffusion framework that jointly models token preservation and repeated revision on the source canvas.
Asynchronous transitions support local and image-wide edits while retaining source content and completed revisions as visual context, without a separate source-token memory or a history of previous canvases.
\item \textbf{Bridge-Derived Training States and Objectives.}
We analytically derive intermediate-state distributions and target-directed transitions by conditioning the MASK-hub Markov process on paired source--target endpoints.
Together with constant paths at unchanged positions, these bridges provide training canvases and discrete-time posterior-matching and continuous-time rate-matching objectives.
\item \textbf{Image Editing and Controlled Validation of Revision.}
We demonstrate improved image-editing quality and source preservation, with controlled ablations supporting bridge-derived training states and transition-matching objectives.
Further evaluation on visual reasoning tasks shows that repeated token revision improves accuracy under the same 30-update sampling schedule.
\end{enumerate}

\section{Related Work}
\label{sec:related}
\paragraph{Image editing with discrete generative models.}
A central distinction in discrete image editing is whether source tokens serve as a reference sequence or as the state being revised.
Models such as Lumina-DiMOO and LLaDA2.0-Uni support editing through conditional target generation \citep{xin2025luminadimoo,inclusionai2026llada20uni}.
Inversion-based methods instead recover an editing trajectory from the source using a pretrained generator (\cref{fig:editing-overview}b).
DICE \citep{he2024dice} records noise sequences and masking patterns for reconstruction and editing, while GIDE \citep{zhu2026gide} combines grounding \citep{ravi2025sam2,carion2026sam3}, discrete noise inversion \citep{huberman2024ddim}, and refinement.
These approaches enable editing through inversion and sampling; PaRDi learns preservation and revision as source-to-target dynamics from paired images, starting each edit from the source tokens.

\paragraph{Token revision and remasking.}
The standard reverse process of absorbing-state diffusion reveals masked tokens while leaving visible values unchanged \citep{sahoo2024mdlm}.
ReMDM derives a remasking sampler for pretrained masked diffusion models, enabling repeated refinement within a diffusion formulation \citep{wang2025remdm}.
Reflective Masking learns revision through tokenwise cross-entropy on prescribed labels and hand-designed training trajectories \citep{zhang2026reflective}.
Its History Reference mechanism retains information from previous states to guide subsequent revisions.
PaRDi instead supervises the transition probabilities or rates induced by target-token predictions, using training states and transition targets from the same endpoint-conditioned process.
Its predictor reads the current canvas, instruction, and time without a separate history representation.
We develop the relationship between revision-label CE and transition matching in Sections~B.4 and B.5.

\paragraph{Diffusion bridges and transition learning.}
Continuous-state diffusion bridges have been studied for distribution transport \citep{debortoli2021dsb}.
I$^2$SB develops a continuous-state bridge for image restoration, connecting degraded and clean images through analytic intermediate distributions \citep{liu2023i2sb}.
In discrete state spaces, \citet{campbell2022ct} extend denoising models such as D3PM \citep{austin2021d3pm} to continuous time, using Markov jump processes to learn noise-to-data generation.
Discrete Flow Matching specifies probability paths and derives their sampling dynamics from learned endpoint posteriors \citep{gat2024dfm}.
PaRDi constructs a discrete source-to-target bridge for instruction-guided image editing.
Its MASK-hub transitions explicitly model preservation and repeated revision on the source canvas, while conditioning on paired endpoints determines both intermediate training states and transition supervision.
This yields posterior- and rate-matching objectives for the same editing process.

\section{PaRDi for In-Place Editing}
\label{sec:mhb}

PaRDi first defines how tokens can change, then conditions this process on paired images to obtain training canvases and transition targets.
At inference, predicted target probabilities replace the observed target in the transition map (\cref{fig:overview}).
We develop the continuous-time formulation below; its discrete-time counterpart and posterior-matching objective are given in Sections~A.1 and B, with the small-step connection established in Proposition~2.

\subsection{Problem Formulation}
A visual tokenizer represents the source and target images as $\mathbf s,\mathbf y\in\V^N$, with $N$ spatial tokens from a visible vocabulary $\V$ of size $V$.
At position $i$, $s_i$ and $y_i$ denote the paired source and target values.
The current canvas $\mathbf X_\tau\in\Vm^N$, where $\Vm=\V\cup\{\masktok\}$, occupies the same spatial positions throughout editing.
Training uses paired endpoints and an instruction $c$; inference starts from $\mathbf s$ with only the source image and instruction available.
% Region annotations are used to prepare training endpoints as described in Section~C, rather than supplied as inference inputs.

Time $\tau\in[0,1]$ increases from target to source, with $\mathbf X_0=\mathbf y$ and $\mathbf X_1=\mathbf s$; generation runs in decreasing $\tau$.
For a single-token derivation, write $s,y$ for the endpoints and $X_\tau$ for the current value.

\subsection{The MASK-Hub Markov Process}
\begin{figure}[t]
\centering
\includegraphics[width=\linewidth]{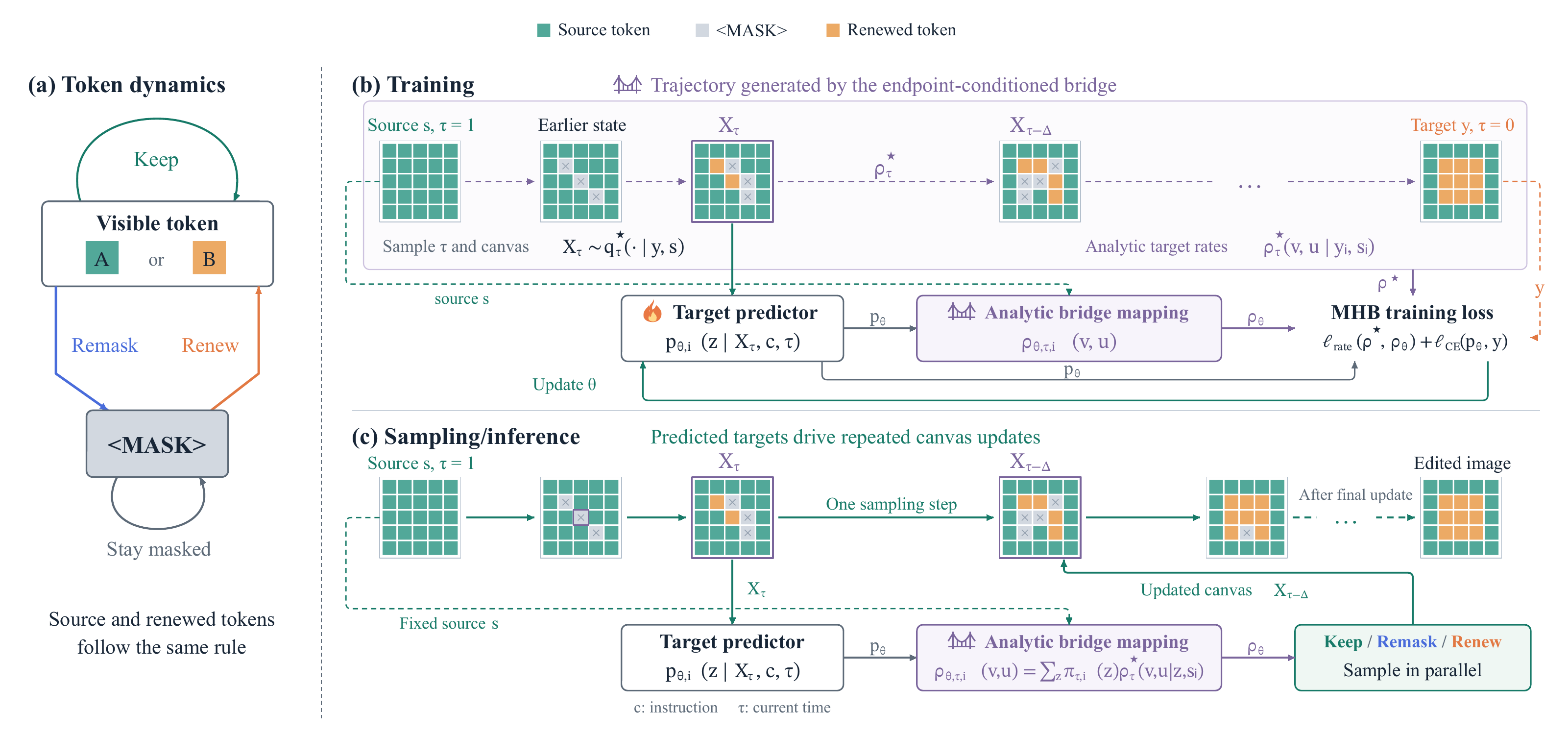}
\vspace{-7mm}
\caption{PaRDi dynamics, training, and sampling.
(a) Visible tokens can be kept or remasked, while masked tokens can remain masked or be renewed; source and renewed tokens follow the same rule.
(b) Paired endpoints provide intermediate training canvases and analytic transition targets; transition matching and Target CE train the same target-token predictor.
(c) Predicted target probabilities induce transition probabilities or rates for parallel sampled updates.
The source initializes the canvas and enters the analytic mapping; the predictor reads the current canvas, instruction, and time.}
\label{fig:overview}
\vspace{-4mm}
\end{figure}

We define a MASK-hub Markov process that connects distinct visible values $A,B\in\V$ through MASK (\cref{fig:overview}a),
\[
 \text{visible }A\ \longrightarrow\ \masktok\ \longrightarrow\
 \text{visible }B.
\]
A single jump cannot replace one visible value directly with another.
A visible token can retain its value or become masked, and a masked token can remain masked or reveal a value.
Let $\lambda_\tau,\mu_\tau\geq0$ be the masking and reveal rates, and let $r_s$ be a full-support distribution on $\V$, fixed across time and target hypotheses for a given $s$.
Our implementation uses $r_s(v)=1/V$.
Ordering visible states before $\masktok$, the single-token MASK-hub process has the transition-rate matrix (generator)
\begin{equation}
R_\tau=
\begin{pmatrix}
-\lambda_\tau I_V&\lambda_\tau\mathbf1_V\\
\mu_\tau\boldsymbol r_s^\top&-\mu_\tau
\end{pmatrix},\qquad \tau\in[0,1].
\label{eq:generator}
\end{equation}
Here $I_V$ is the identity, $\mathbf1_V$ is the all-ones column, and $\boldsymbol r_s=(r_s(v))_{v\in\V}$.
For $u\ne v$, $R_\tau(u,v)$ is the instantaneous rate of the jump $u\to v$ as $\tau$ increases; diagonal entries make each row sum to zero.
Renewal leaves a token subject to the same transition rule, allowing further revision.
The canvas-level Markov process is the product of these single-token processes, with independent masking and renewal times across positions.
A position can therefore be renewed while others retain their current values, without a canvas-wide mask-then-refill order.

\subsection{Endpoint-Conditioned Bridges}
Conditioning the MASK-hub Markov process on a source--target pair yields a bridge that provides intermediate training states and target-directed transitions.
Writing $\Pr_R$ for probabilities under the MASK-hub process defined by \cref{eq:generator}, define the forward message $F_\tau^y(v)=\Pr_R(X_\tau=v\mid X_0=y)$ and source-side message $h_\tau^s(v)=\Pr_R(X_1=s\mid X_\tau=v)$.
They measure the probability of reaching $v$ from the target and continuing from $v$ to the source, respectively.
Conditioning on both endpoints gives
\begin{equation}
q_\tau^{\br}(v\mid y,s)=\frac{F_\tau^y(v)h_\tau^s(v)}{Z(y,s)},
\qquad Z(y,s)=F_1^y(s)>0.
\label{eq:bridge}
\end{equation}
Sampling this distribution supplies intermediate training states; $Z(y,s)$ is the probability of reaching $s$ from $y$ under the MASK-hub Markov process.
At a state with positive bridge mass, the target-directed jump $v\to u$ has rate \citep{campbell2022ct}
\begin{equation}
\rho_\tau^{\br}(v,u\mid y,s)
=R_\tau(u,v)\frac{F_\tau^y(u)}{F_\tau^y(v)},\qquad u\ne v.
\label{eq:reverse-rate}
\end{equation}
This rate specifies how the sampled state should change toward the target, providing supervision per unit decrease in $\tau$.
The source-side message shapes the training-state distribution and cancels from the local reverse rate once the current state is given.

A bridge with identical endpoints may still change a token and later restore it.
To supervise continuous preservation at unchanged positions, we select a constant path when $y=s$.
Writing $\delta_a$ for a point mass at state $a$, the resulting training marginal is
\begin{equation}
q_\tau^\star(v\mid y,s)=
\begin{cases}
\delta_s(v),&y=s,\\
q_\tau^{\br}(v\mid y,s),&y\ne s.
\end{cases}
\label{eq:identity-marginal}
\end{equation}
Its outgoing rates $\rho_\tau^\star$ are zero for $y=s$ and otherwise given by \cref{eq:reverse-rate}.
Sampling these bridge and identity-path marginals supplies the training canvas and its local transition targets (\cref{fig:overview}b).

The hub structure makes the bridge quantities computable through a few scalar coefficients.
Extending $r_s(\masktok)=0$, the forward message has the form
\begin{equation}
F_\tau^y(v)=A_\tau\delta_y(v)+C_\tau r_s(v)+M_\tau\delta_{\masktok}(v),
\qquad A_\tau+C_\tau+M_\tau=1.
\label{eq:compact-continuous-message}
\end{equation}
The nonnegative coefficients track mass that has not left the target, mass drawn from the visible proposal, and MASK mass.
They follow three scalar differential equations, with an analogous three-coefficient representation for the source-side message.
Propagating these coefficients has constant size; evaluating a visible distribution costs $O(V)$ per token without a dense $(V+1)\times(V+1)$ transition table.
Section~A gives the recurrences, differential equations, and proofs.

\subsection{Learning Bridge-Induced Transitions}
\label{sec:learning}

For each training pair $(\mathbf s,\mathbf y,c)$, we sample a time $\tau$ and a canvas from $q_\tau^\star(\mathbf x\mid\mathbf y,\mathbf s)=\prod_i q_\tau^\star(x_i\mid y_i,s_i)$.
The model, parameterized by $\theta$, predicts $p_{\theta,i}(z\mid\mathbf X_\tau,c,\tau)$ over candidate target values $z\in\V$.
At the current value $v=X_{\tau,i}$, retain only endpoint hypotheses whose bridge or identity path can occupy $v$.
Renormalizing the prediction over this compatible set $\mathcal C_\tau(v;s_i)$ gives $\pi_{\tau,i}(z)$ (Equation~(25)).
Each candidate endpoint supplies analytic transition rates; averaging them with these predicted probabilities gives
\begin{equation}
\rho_{\theta,\tau,i}(v,u)=\sum_{z\in\mathcal C_\tau(v;s_i)}\pi_{\tau,i}(z)
\rho_\tau^\star(v,u\mid z,s_i),\qquad u\ne v.
\label{eq:mixture}
\end{equation}
The target predictor in \cref{fig:overview}c estimates target-token probabilities from the current canvas, instruction, and time; the analytic bridge mapping converts them into revision rates without a separate action predictor.
These rates govern the parallel keep, remask, and renew updates in \cref{fig:overview}c, making each token's preservation and revision depend on the full visual context.
At a source-valued position, greater probability assigned to the unchanged endpoint reduces the remasking rate.

We match the induced rates to those conditioned on the observed target.
For nonnegative rates $a,b$, define $\PoisKL(a,b)=a\log(a/b)-a+b$, with zero-rate limits specified in Section~B.
The \emph{PaRDi rate loss} is
\begin{equation}
\ell_{\mathrm{rate},i}
=\sum_{u\in\Vm\setminus\{v\}}\PoisKL\!\left(
\rho^\star_\tau(v,u\mid y_i,s_i),
\rho_{\theta,\tau,i}(v,u)\right).
\label{eq:rate-loss}
\end{equation}
At a visible state, MASK is the only outgoing destination, so the loss supervises when to withdraw the current value and how likely it is to remain unchanged over an interval.
At MASK, target and model total rates agree, and the loss supervises which value to reveal.
The intensity--destination decomposition in Equation~(31) makes these two roles explicit.
Auxiliary \emph{Target CE}, $\ell_{\mathrm{CE},i}=-\log p_{\theta,i}(y_i\mid\mathbf X_\tau,c,\tau)$, directly supervises the endpoint value.
The joint objective is
\begin{equation}
\mathcal L(\theta)=\E\!\left[
\frac1N\sum_{i=1}^N
\left(w_{\mathrm{dyn}}\ell_{\mathrm{rate},i}
      +w_{\mathrm{CE}}\ell_{\mathrm{CE},i}\right)\right].
\label{eq:practical}
\end{equation}
The expectation is over training pairs, times sampled uniformly from $[\varepsilon_{\mathrm{tr}},1-\varepsilon_{\mathrm{tr}})$ with an endpoint cutoff $0<\varepsilon_{\mathrm{tr}}<1/2$, and canvases drawn from $q_\tau^\star$.
We use $w_{\mathrm{dyn}}=w_{\mathrm{CE}}=1$ and average over all $N$ tokens, including unchanged positions.
Together, transition matching and Target CE train the predictor to assign probabilities to target values that both match the desired content and induce appropriate preservation and revision dynamics.

\subsection{Inference on the Source Canvas}
\label{sec:sampling}

% \textsc{Encode} and \textsc{Decode} use the visual tokenizer and decoder; classifier-free guidance (CFG) modifies target logits before normalization.

Starting from $\mathbf X_1=\mathbf s$, each step applies classifier-free guidance (CFG) \citep{schiff2025discretecfg} and compatibility normalization to target predictions, then forms rates $b_i(u)=\rho_{\theta,\tau,i}(X_i,u)$ via \cref{eq:mixture}.
For a time decrement $\Delta$ and total rate $\Lambda_i=\sum_{u\ne X_i}b_i(u)$, token $i$ stays unchanged with probability $e^{-\Lambda_i\Delta}$ and otherwise draws a destination from $b_i/\Lambda_i$; zero-rate tokens remain unchanged.
This frozen-rate approximation uses the same canvas for all rates before parallel updates, permitting at most one jump per token per step and further revision in later steps.
We use 30 uniform updates to $\varepsilon=10^{-6}$, followed by conditional MASK completion (Section~C.5).
Algorithm~4 in Section~E gives the complete numerical sampler.

\begin{table}[t]
\centering\small
\caption{General-purpose image editing.
Methods are grouped into reference-based regeneration and in-place editing, with model families shown within each group.
PIE keep is the fraction of non-edited tokens that remain unchanged; PIE leak is the fraction of changed tokens that lie in the non-edited.}
\label{tab:editing}
\setlength{\tabcolsep}{6.25pt}
\renewcommand{\arraystretch}{0.8}
% Match data-row padding above and below, independent of rule spacing.
\setlength{\aboverulesep}{0pt}
\newcommand{\editrowstrut}{\rule[-4pt]{0pt}{12pt}}
\newcommand{\editfamily}[1]{\rule[-2.5pt]{0pt}{9pt}\raisebox{-0.3pt}{\fontsize{7}{8}\selectfont$\blacktriangledown$\enspace\textit{#1}}}
\begin{tabular}{clcccc}
\toprule
& Method & GEdit-EN $\uparrow$ & ImgEdit $\uparrow$ & PIE keep (\%) $\uparrow$ & PIE leak (\%) $\downarrow$\\
\midrule
\multirow{8}{*}[-8pt]{\rotatebox{90}{Ref.-based Regen.}}
& \multicolumn{5}{>{\columncolor{mhbmaskgray}}l}{\editfamily{Autoregressive}}\\
& \editrowstrut UniAR \citep{peng2026uniar} & 5.31 & 3.73 & 0.00 & \underline{31.62}\\
\cmidrule{2-6}
& \multicolumn{5}{>{\columncolor{mhbmaskgray}}l}{\editfamily{Masked Generative Models}}\\
& \editrowstrut EditMGT \citep{chow2026editmgt} & 5.87 & 2.94 & 33.60 & 44.60\\
\cmidrule{2-6}
& \multicolumn{5}{>{\columncolor{mhbmaskgray}}l}{\editfamily{Discrete Diffusion Models}}\\
& \editrowstrut Lumina-DiMOO \citep{xin2025luminadimoo} & 3.91 & 2.77 & 87.39 & \underline{31.62}\\
\cmidrule{2-6}
& \multicolumn{5}{>{\columncolor{mhbmaskgray}}l}{\editfamily{Block Discrete Diffusion Models}}\\
& \editrowstrut LLaDA2.0-Uni \citep{inclusionai2026llada20uni} & \underline{6.61} & \underline{3.92} & 59.72 & 45.97\\
\midrule
\multirow{5}{*}[-3pt]{\rotatebox{90}{In-place Edit}}
& \multicolumn{5}{>{\columncolor{mhbmaskgray}}l}{\editfamily{Training-Free In-Place Token Editing}}\\
& \editrowstrut DICE \citep{he2024dice} & 2.89 & 2.22 & \underline{88.87} & 42.31\\
& \editrowstrut GIDE \citep{zhu2026gide} & 4.49 & 2.89 & 69.40 & 36.12\\
\cmidrule{2-6}
& \multicolumn{5}{>{\columncolor{mhbmaskgray}}l}{\editfamily{Discrete Diffusion Bridges}}\\
& \cellcolor{mhbgreen}\editrowstrut\textbf{PaRDi}
& \cellcolor{mhbgreen}\textbf{6.98}
& \cellcolor{mhbgreen}\textbf{3.95}
& \cellcolor{mhbgreen}\textbf{92.27}
& \cellcolor{mhbgreen}\textbf{14.19}\\
\bottomrule
\end{tabular}
\vspace{-4mm}
\end{table}

\section{Experiments}
\label{sec:experiments}

We evaluate editing quality and preservation, isolate the contributions of transition structure and training, and test repeated revision on visual reasoning tasks.
All baseline methods use their officially released weights and the inference settings recommended by their authors.

\subsection{General-Purpose Image Editing}
\label{sec:editing}

\paragraph{Setup.}
We evaluate instruction following on the English split of GEdit-Bench \citep{liu2025step1x} and the Basic split of ImgEdit-Bench \citep{ye2025imgedit}, and use PIE-Bench \citep{brooks2023instructpix2pix} to measure changes outside the annotated edit region.
PaRDi adapts LLaDA2.0-Uni on the image-editing datasets listed in Section~C.3.
Preprocessing, endpoint construction, and inference settings appear in Section~C.

\begin{figure}[t]
\centering
\includegraphics[width=\linewidth]{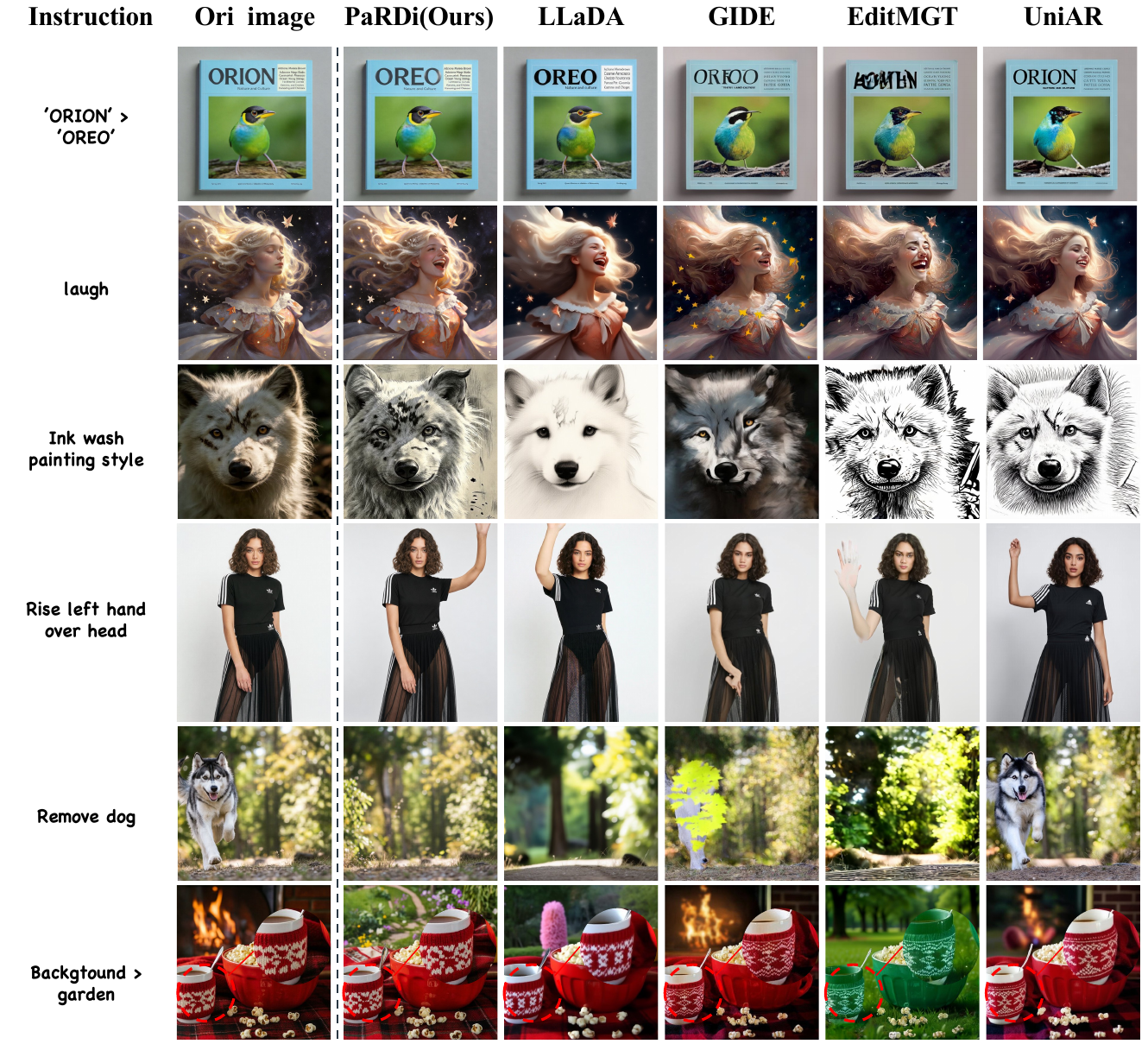}
\vspace{-5mm}
\caption{Qualitative image-editing comparisons across text, expression, style, pose, object removal, and background edits.
Each row shows an instruction, the source image, and outputs from PaRDi and four baseline methods.
The enlarged details in the final row highlight the foreground cup sleeve's pattern, which should remain unchanged during background replacement.}
\label{fig:editing-showcase}
\vspace{-4mm}
\end{figure}

\paragraph{Results.}
PaRDi combines effective instruction following with stronger preservation of unrelated source content (\cref{tab:editing}).
Compared with its LLaDA2.0-Uni backbone, GEdit-EN improves from 6.61 to 6.98 while PIE background token retention rises from 59.72\% to 92.27\%.
The comparisons in \cref{fig:editing-showcase} make this joint improvement visible across changes to text, appearance, objects, and backgrounds.
PaRDi carries out the requested modifications while better retaining scene composition and fine details outside the intended change, consistent with its lower token leakage.
In the final row, the enlarged foreground details show PaRDi preserving the knitted pattern on the cup sleeve while replacing the background.
The PIE-Target CLIP \citep{radford2021clip} results in Section~D.2 further show that this preservation is accompanied by strong semantic alignment within the edited region.
Category-level results and additional qualitative comparisons appear in Sections~D.1 and D.3.

\subsection{In-Place Editing and Transition Structure}
\label{sec:structure}

\Cref{tab:structure} compares the canvas interfaces in \cref{fig:editing-overview} and the transition topology in \cref{fig:overview}a.
Absorbing-state diffusion starts from a separate fully masked canvas; the uniform-transition bridge starts from the source and allows direct visible-value replacement; PaRDi starts from the source and routes replacement through MASK.
We present their Markov transition matrices in Section~A.2.
We match training data, trainable parameter count, sample exposure, and evaluation settings across variants.

The source-to-target bridges improve preservation and reduce latency relative to separate-target absorbing generation (\cref{tab:structure}).
Among these bridges, the MASK hub provides further gains with source initialization and endpoint conditioning fixed, raising ImgEdit from 3.63 to 3.95 and reducing leakage from 18.51\% to 14.19\%.
This joint improvement shows that the MASK hub supports more selective editing, improving the requested changes while better retaining unrelated content.
PaRDi also runs in approximately half the time of the absorbing baseline.

\subsection{Bridge-Derived States and Transition Matching}
\label{sec:understanding}

We separately test the intermediate training canvases and transition supervision supplied by the bridge (\cref{fig:overview}b).
The revised hand-designed control \citep{zhang2026reflective} matches PaRDi's full-codebook uniform proposal and its mixture weight at every training time, while retaining a manually specified source--MASK--target schedule (Equation~(49)).
For each state distribution, \cref{tab:learning} compares Target CE alone and its combinations with Keep/remask CE or the PaRDi rate loss, using the same target-token head and sampler.
Keep/remask CE tests classification supervision within this shared interface; Sections~B.4 and B.5 relates it to the revision-label CE of Reflective Masking \citep{zhang2026reflective}.
State construction and diagnostic settings appear in Section~C.2.

\begin{table}[t]
\centering\small
\caption{Effects of canvas initialization and transition topology.
Sampling arrows show allowed transitions between visible values $A,B,C,\ldots$ and MASK.
Relative time is normalized to PaRDi.}
\label{tab:structure}
\setlength{\tabcolsep}{3pt} \resizebox{\linewidth}{!}{%
\begin{tabular}{lllrrrrr}
\toprule
Process & Initial canvas & Sampling transitions & GEdit-EN $\uparrow$ & ImgEdit $\uparrow$ & Keep (\%) $\uparrow$ & Leak (\%) $\downarrow$ & Time (\%) $\downarrow$\\
\midrule
Absorbing-state diffusion
& Full \texttt{<MASK>}
& $\texttt{<MASK>}\to\{A,B,C,\ldots\}$
& 6.61 & 3.52 & 84.52 & 31.84 & 193.60\\
Uniform-transition bridge
& Source
& $A\to\{A,B,C,\ldots\}$
& \underline{6.78} & \underline{3.63} & \underline{91.38} & \underline{18.51} & \underline{126.00}\\
\rowcolor{mhbgreen}\shadedrowstrut\textbf{MASK-hub bridge (PaRDi)}
& Source
& $\{A,B,C,\ldots\}\leftrightarrow\texttt{<MASK>}$
& \textbf{6.98} & \textbf{3.95} & \textbf{92.27} & \textbf{14.19} & \textbf{100.00}\\
\bottomrule
\end{tabular}}
\vspace{-4mm}
\end{table}

% \vspace{-25mm}

\begin{table}[t]
\centering\small
\caption{Training-state and objective ablation.
The revised control matches proposal weights over time and shares the target-token head and PaRDi sampler.
Target CE and rate divergence use shared held-out PaRDi bridge states, times, and token averaging.
Rate divergence diagnoses how closely model-induced rates match endpoint-conditioned bridge rates.}
\label{tab:learning}
\setlength{\tabcolsep}{2.5pt} \resizebox{\linewidth}{!}{%
\begin{tabular}{llrrrrrr}
\toprule
Training states & Objective & GEdit-EN $\uparrow$ & ImgEdit $\uparrow$ & Keep (\%) $\uparrow$ & Leak (\%) $\downarrow$
& Target CE $\downarrow$ & Rate divergence $\downarrow$\\
\midrule
% Updated editing scores: Target CE (09) 1.875 / 1.7711 / 82.48 / 22.87;
% Target CE + PaRDi rate loss (08) 2.571 / 1.9322 / 85.45 / 21.49.
% Diagnostics (Target CE / rate divergence): 09 1.3647 / 1.4724;
% 08 1.2676 / 1.4273. Target CE is displayed to two decimal places.
Hand-designed edit states & Target CE & 1.88 & 1.77 & 82.48 & 22.87 & 1.36 & 1.4724\\
Hand-designed edit states & Target CE + Keep/remask CE & 2.21 & 1.88 & 85.28 & 20.46 & 1.34 & 1.4653\\
Hand-designed edit states & Target CE + PaRDi rate loss & 2.57 & 1.93 & 85.45 & 21.49 & 1.27 & 1.4273\\
PaRDi bridge states & Target CE & 6.33 & 3.44 & 87.43 & \underline{17.85} & 0.96 & \underline{1.1446}\\
% Author-reported Keep/remask-CE values: GEdit-EN 6.735; ImgEdit 3.7880;
% PIE Keep 89.65 percent; PIE Leak 18.75 percent.
% Diagnostic values: PaRDi rate loss 1.145111; Target CE 0.951702.
PaRDi bridge states & Target CE + Keep/remask CE & \underline{6.74} & \underline{3.79} & \underline{89.65} & 18.75 & \underline{0.95} & 1.1451\\
\rowcolor{mhbgreen}\shadedrowstrut PaRDi bridge states & Target CE + PaRDi rate loss & \textbf{6.98} & \textbf{3.95} & \textbf{92.27} & \textbf{14.19} & \textbf{0.83} & \textbf{1.1364}\\
\bottomrule
\end{tabular}}
\vspace{-4mm}
\end{table}

Matching the proposal distribution and its time-dependent weight controls both the candidate values and their probability mass.
The updated state comparison therefore tests how the remaining mass is allocated among source values, MASK, and target values, under the same Target CE and PaRDi sampler.
Repeating this comparison with each augmented objective tests whether the effect of state construction persists across supervision choices.

Transition matching further improves how the model revises these canvases.
On bridge states, adding Keep/remask CE improves editing scores but increases leakage from 17.85\% to 18.75\%; adding the PaRDi rate loss improves editing while reducing leakage to 14.19\%.
Among the bridge-state variants, the full objective also gives the lowest held-out Target CE and rate divergence, reflecting both improved target prediction and a closer fit to the bridge dynamics.
On these states, transition matching improves editing quality while preserving structure.

\subsection{Visual Reasoning}
\label{sec:solving}

DiffThinker frames visual reasoning as image-to-image generation \citep{he2025diffthinker}, while EndoCoT iteratively refines latent thought states to guide diffusion denoising \citep{dai2026endocot}.
Here, editing requires preserving the given problem while constructing a solution that satisfies task constraints.

\paragraph{Setup.}
The model receives a rendered problem and solves the same canvas.
We evaluate Maze pathfinding, Euclidean TSP, Sudoku, and VSP using deterministic task checks.
Instances are disjoint across splits and stratified by difficulty values in \cref{tab:solving}.
The DiffThinker baseline \citep{he2025diffthinker} uses its official checkpoint and recommended inference settings.

% \input{figures/showcase/visual_reasoning}

% \begin{table}[t]
% \centering\footnotesize
% \caption{Visual reasoning accuracy (\%).
% Avg. is the unweighted mean over the 14 difficulty settings.
% Best results are bold and second-best results are underlined.}
% \label{tab:solving}
% \setlength{\tabcolsep}{4pt}
% \begin{tabular}{lrrrrrrrrrrrrrrr}
% \toprule
% \multirow{2}{*}{Model}
% & \multicolumn{4}{c}{Maze}
% & \multicolumn{3}{c}{TSP}
% & \multicolumn{3}{c}{Sudoku}
% & \multicolumn{4}{c}{VSP}
% & \multirow{2}{*}{Avg.}\\
% \cmidrule(lr){2-5}\cmidrule(lr){6-8}\cmidrule(lr){9-11}\cmidrule(lr){12-15}
% & 4 & 5 & 6 & 7
% & 9 & 12 & 15
% & 30 & 35 & 40
% & 4 & 8 & 12 & 16 & \\
% \midrule
% DiffThinker
% & \underline{96} & \underline{97} & \underline{81} & \underline{87}
% & \textbf{81} & \underline{64} & \underline{49}
% & \underline{36} & \underline{24} & \underline{44}
% & \textbf{100} & \textbf{100} & \underline{99} & \underline{97} & \underline{75.36}\\
% \rowcolor{mhbgreen}\shadedrowstrut\textbf{PaRDi (Ours)}
% & \textbf{99} & \textbf{100} & \textbf{100} & \textbf{98}
% & \textbf{81} & \textbf{71} & \textbf{54}
% & \textbf{57} & \textbf{78} & \textbf{84}
% & \textbf{100} & \textbf{100} & \textbf{100} & \textbf{100} & \textbf{87.29}\\
% \bottomrule
% \end{tabular}
% \vspace{2pt}

% \end{table}

\begin{table}[t]
\centering\footnotesize
\caption{Visual reasoning accuracy (\%).
Avg. is the unweighted mean over the 14 difficulty settings.}
\label{tab:solving}
\setlength{\tabcolsep}{4pt}
\begin{tabular}{lrrrrrrrrrrrrrrr}
\toprule
\multirow{2}{*}{Model}
& \multicolumn{4}{c}{Maze $\uparrow$}
& \multicolumn{3}{c}{TSP $\uparrow$}
& \multicolumn{3}{c}{Sudoku $\uparrow$}
& \multicolumn{4}{c}{VSP $\uparrow$}
& \multirow{2}{*}{Avg. $\uparrow$}\\
\cmidrule(lr){2-5}\cmidrule(lr){6-8}\cmidrule(lr){9-11}\cmidrule(lr){12-15}
& 4 & 5 & 6 & 7
& 9 & 12 & 15
& 30 & 35 & 40
& 4 & 8 & 12 & 16 & \\
\midrule
DiffThinker
& \underline{96} & \underline{97} & \underline{81} & \underline{87}
& \textbf{81} & \underline{64} & \underline{49}
& \underline{36} & \underline{24} & \underline{44}
& \textbf{100} & \textbf{100} & \underline{99} & \underline{97} & \underline{75.36}\\
\rowcolor{mhbgreen}\shadedrowstrut\textbf{PaRDi (Ours)}
& \textbf{99} & \textbf{100} & \textbf{100} & \textbf{98}
& \textbf{81} & \textbf{71} & \textbf{54}
& \textbf{57} & \textbf{78} & \textbf{84}
& \textbf{100} & \textbf{100} & \textbf{100} & \textbf{100} & \textbf{87.29}\\
\bottomrule
\end{tabular}
% \vspace{-2mm}
\end{table}

\begin{figure}[t]
\centering
\includegraphics[width=\linewidth]{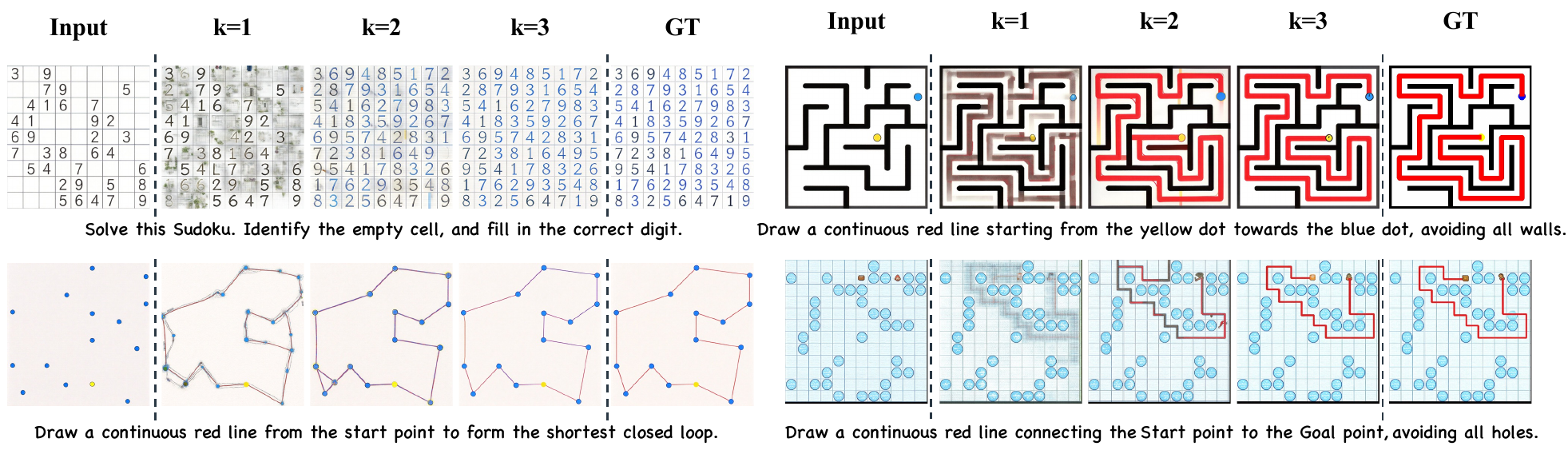}
\vspace{-6mm}
\caption{Visual-reasoning examples under per-token revision caps $K=1,2,3$.
Sudoku, Maze, TSP, and VSP are shown from top left to bottom right, each with the input, PaRDi outputs, and a ground-truth solution (GT).
Additional examples with $K=1,2,3,4$ appear in Section~D.4.}
\label{fig:reasoning-showcase}
% \vspace{-2mm}
\end{figure}

\begin{figure}[!t]
\centering
\includegraphics[width=\linewidth]{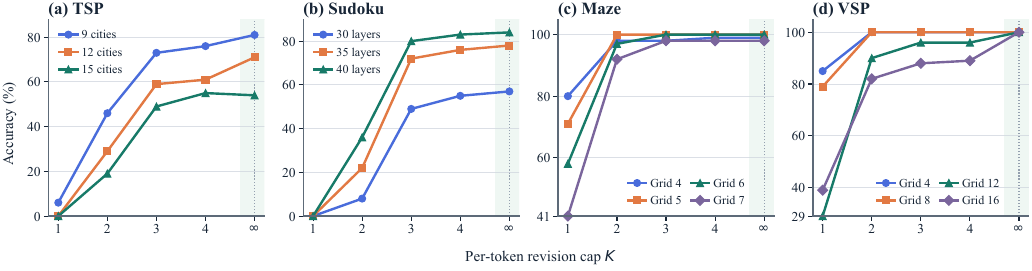}
\vspace{-6mm}
\caption{Effect of the per-token revision cap $K$ on visual reasoning.
All caps use the same 30-update time grid and terminal completion rule.
Each line represents one difficulty setting, and the shaded $K=\infty$ column reproduces the unrestricted results from \cref{tab:solving}.}
\label{fig:revision-budget}
\vspace{-4mm}
\end{figure}

\paragraph{Results.}
PaRDi raises average accuracy from 75.36\% to 87.29\% (\cref{tab:solving}).
Largest gains occur on Sudoku, where grid decisions must satisfy joint constraints; accuracy improves by 21--54 points across three settings.
Every Maze setting improves, while TSP gains are modest and VSP reaches full accuracy from a strong baseline.
These results extend in-place revision from appearance changes to constructing solutions governed by canvas-wide relationships.

\paragraph{Inference-time revision budget.}
We limit the repeated revisions permitted by the sampling loop in \cref{fig:overview}c by setting a per-token cap $K$ on \texttt{<MASK>}-to-visible renewals.
$K=1$ locks a token after its first reveal, whereas $K=\infty$ is the unrestricted sampler used for the main results (30 steps; at most 15 renewals per token).
All settings share the checkpoint, 30-update time grid, guidance, and terminal completion rule; only the per-token revision cap changes.

Allowing revealed tokens to change improves final accuracy under this shared schedule (\cref{fig:revision-budget}).
Increasing $K$ from 1 to 3 raises TSP accuracy from 2.00\% to 60.33\% and Sudoku accuracy from 0.00\% to 67.00\%.
Maze and smaller VSP settings approach saturation early, while TSP, Sudoku, and larger VSP settings continue benefiting from additional revision.
Outputs in \cref{fig:reasoning-showcase} and Section~D.4 connect these gains to solution structure, with more complete paths and more consistent digit assignments at higher caps.
Together, these results show local transition supervision supports effective repeated revision without explicit multi-round solution trajectories.
The GEdit-EN sweep in Figure~6 shows a similar trend, rising from 3.93 at $K=1$ to 6.98 without a cap.

\section{Conclusion}
\label{sec:discussion}
PaRDi makes preservation and revision part of the diffusion dynamics on the source canvas.
Endpoint-conditioned bridges and constant paths at unchanged positions jointly provide training canvases and transition supervision.
Editing experiments demonstrate gains in quality and preservation, while visual reasoning shows the value of repeated revision under the same integration schedule.

PaRDi depends on the quality of the discrete visual tokenizer and on paired source--target supervision.
Preservation at inference remains learned, and continuous-time sampling numerically approximates the analytic rates.

% Flush all main-text floats before recording the inclusive page count.
\clearpage
\typeout{MHB_MAIN_TEXT_PAGES=\number\numexpr\value{page}-1\relax}
\section*{Reproducibility Statement}
The appendices provide bridge derivations, learning objectives and their estimators, and training and sampling algorithms.
Section~C specifies the training populations, endpoint preprocessing, ablation controls, and inference and scoring settings.

\section*{Ethics Statement}
Image editing can be used to manipulate depictions of people and events.
Use of image-editing systems requires attention to consent, privacy, and the provenance of edited content.
The reported evaluations measure editing quality and preservation, not misuse resistance.

\section*{AI use statement}
We used AI tools for translation, language polishing, and grammar correction. The authors reviewed and take responsibility for all content.

\nocite{qian2025picobanana400k,xiong2026bridge}
\bibliography{references}
\bibliographystyle{iclr2027_conference}
\end{document}